\documentclass[conference]{IEEEtran}
\usepackage{times}
\usepackage[numbers]{natbib}
\usepackage{graphicx}
\usepackage{amsmath,amssymb}
\usepackage{booktabs}
\usepackage{xcolor}
\usepackage{balance}
\usepackage{array}
\usepackage{algorithm}
\usepackage{algpseudocode}
\usepackage[bookmarks=true,hidelinks]{hyperref}
\hypersetup{pdfauthor={Jaeyoun Choi, H M Sabbir Ahmad, Mingxin Yu, Ruixiao Yang, Anjali Parashar, Chuchu Fan},pdftitle={Rehearse, Then Act: Safe, Constrained Long-Horizon Manipulation with a Digital Twin},pdfsubject={},pdfkeywords={}}
\title{Rehearse, Then Act: Safe, Constrained Long-Horizon Manipulation with a Digital Twin}
\author{\IEEEauthorblockN{Jaeyoun Choi\IEEEauthorrefmark{1},
H M Sabbir Ahmad\IEEEauthorrefmark{2},
Mingxin Yu\IEEEauthorrefmark{1},
Ruixiao Yang\IEEEauthorrefmark{1},
Anjali Parashar\IEEEauthorrefmark{1},
Chuchu Fan\IEEEauthorrefmark{1}}
\IEEEauthorblockA{\IEEEauthorrefmark{1}Massachusetts Institute of Technology}
\IEEEauthorblockA{\IEEEauthorrefmark{2}Boston University}}

\IEEEoverridecommandlockouts
\makeatletter
\IEEEaftertitletext{\begin{minipage}{\textwidth}\centering
\def\@captype{figure}
\includegraphics[width=\textwidth]{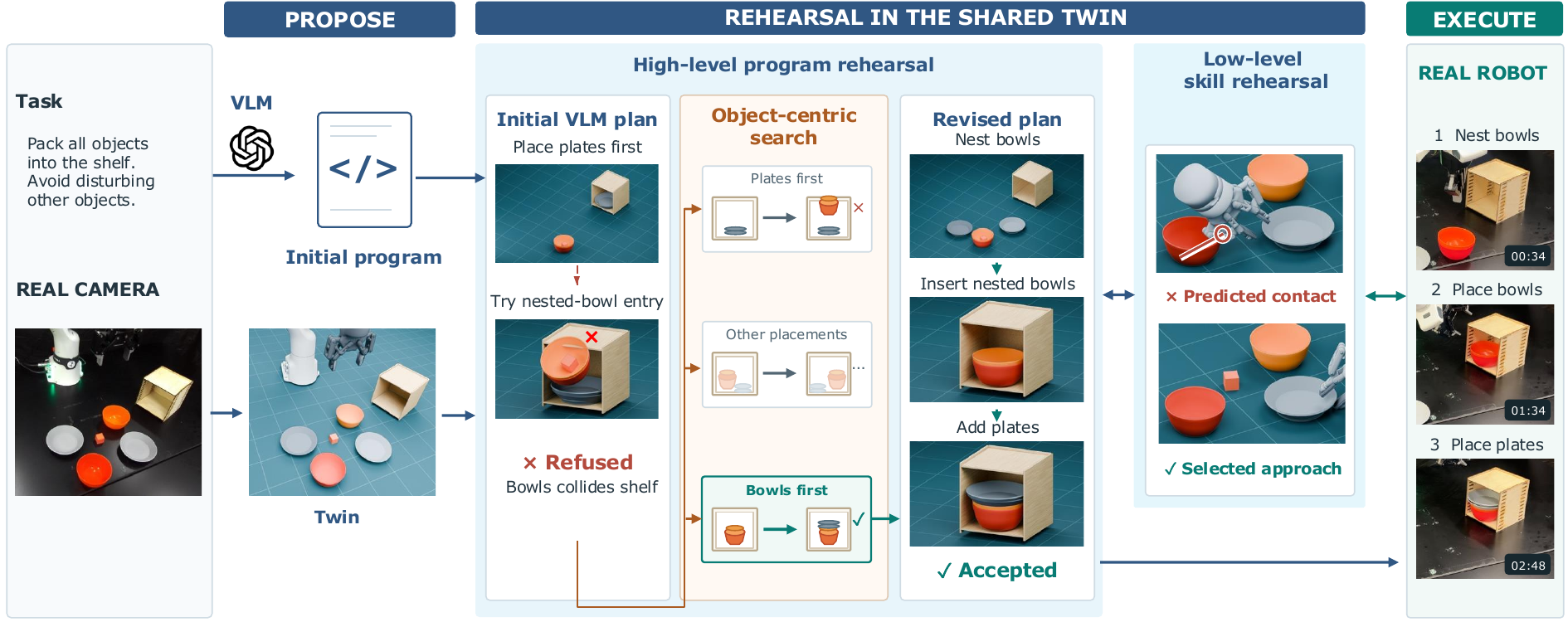}
\caption[]{\textbf{Rehearse, then act.} A robot must pack bowls and plates into a tight shelf, where an early placement can block a later one. A VLM-written program is rehearsed in a digital twin before the robot moves.
\textbf{Propose:} the VLM writes a program from the task and a camera-built twin.
\textbf{Rehearse:} program rehearsal checks the consequences each step leaves for later ones, and search repairs a refused program (here, plates first becomes bowls first). Skill rehearsal then checks each motion for contact.
\textbf{Execute:} the robot runs the accepted program.}
\label{fig:teaser}
\end{minipage}
}
\makeatother
\begin{document}
\maketitle
\thispagestyle{empty}

\begin{abstract}
Long-horizon manipulation under spatial and temporal constraints is challenging because
early actions change what later actions can do: a placement that is feasible now can leave
too little space or time for the steps that follow. Vision-language models
(VLMs) can write robot programs from instructions but rarely anticipate these
consequences. We introduce long-horizon tasks with spatial and temporal
constraints, in which a state-of-the-art VLM's initial programs often fail.
We address this with rehearsal, which plays the program forward in a digital
twin before execution and checks each step in the scene. Rehearsal predicts where objects
end up, checks whether the robot can still grasp and place the next object there, and
adds the expected time to test the deadline. When a program is refused, a cost-guided search rehearses alternative sequences in parallel copies of the twin. If none passes, the VLM rewrites the program, which is rehearsed again.
In simulation, our method raises success from 13.3\% to 100\% on a long-horizon spatial task, and on-time success from 20\% to 95\% on a temporal
task with a 105\,s deadline, declining all remaining cases before execution. On a real robot with a camera-built twin, rehearsal rejects the VLM's
plan in every layout, and the repaired plan succeeds in all five. On the SafeLIBERO safety benchmark, the same pipeline reaches 98.4\% joint
task-and-safety success with camera-estimated poses.
Project page: \url{https://jy-him4u.github.io/rehearse-then-act/}
\end{abstract}

\section{Introduction}
\label{sec:introduction}

Everyday manipulation tasks require long-horizon reasoning under tight spatio-temporal constraints. For example, packing bowls and plates into a shelf compartment with limited overhead clearance requires each object to be carried in without disturbing those already placed, and early placements determine whether sufficient space remains for subsequent objects. Other tasks impose temporal constraints. In cooking, for example, the plan must allow enough stove time for each dish and meet the deadline for the meal. In both cases, actions must be safe to execute now while preserving the feasibility of task completion. This raises a fundamental question: \textbf{How can a robot identify locally feasible actions that preserve long-horizon spatio-temporal feasibility?}

Existing approaches trade off flexible task specification against reasoning about feasibility over the whole task. TAMP reasons jointly about
action sequences and continuous constraints but needs symbolic modeling for
each new requirement~\cite{tamp,pddlstream}. Foundation models select
skills or write programs directly from
language~\cite{saycan,progprompt,sayplan,liang2023code,yang2025guiding}, yet most
check each step only in the current
scene~\cite{saycan,progprompt,safeharness}. Safety methods likewise filter
individual actions~\cite{safedojo,vlsa,synctwin}, and temporal rules are
enforced during execution~\cite{step}. World models and real-to-sim
reconstruction allow plans to be compared before
execution~\cite{feng2025reflective,etot,simify,robotgst}, but predicting
where objects end up does not establish whether the robot can still act on
them or whether the whole plan meets its constraints.

We address this challenge by combining a VLM that writes programs composing robot skills with a digital twin built from RGB-D observations. Before execution, rehearsal in the twin predicts intermediate arrangements through object-level physics, checks subsequent grasps and placements in those arrangements, and compares accumulated duration estimates against timing requirements. These evaluations guide a cost-based search over alternative orders and placements within the VLM-proposed options, allowing the system to revise programs before committing to actions that could prevent task completion. During execution, skills use the updated twin to select collision-free grasps and motions, while execution feedback enables the VLM to generate recovery programs from the reached state.

We make three contributions:
\begin{itemize}
  \item \textbf{An agentic system for safe long-horizon manipulation under spatial and temporal constraints}, which jointly assesses VLM-written programs against both requirements before using them to control the robot.
    \item \textbf{Constraint-guided rehearsal and search}, which checks later object placements and robot grasps in predicted arrangements and accumulated durations against deadlines, and revises programs through search based on these spatial and temporal evaluations.

    \item \textbf{Validation in simulation and on real hardware}, where rehearsal
  substantially improves on the VLM's original programs under spatial and temporal
  constraints, and reaching 98.4\% joint task-and-safety success on the SafeLIBERO benchmark.
\end{itemize}

\section{Related Work}
\noindent\textbf{VLM agents for manipulation.}
VLAs such as OpenVLA~\cite{openvla} and $\pi_{0.5}$~\cite{pi05} map
observations and language directly to actions. Program-writing agents
instead let a VLM compose skills in code~\cite{liang2023code}, and
PRoC3S~\cite{proc3s} and VLM-TAMP~\cite{yang2025guiding} ground such
proposals with constraint solving or task-and-motion
planning~\cite{pddlstream}. Our system belongs to this family. It differs
in that the program is rehearsed, and reordered if needed, in a twin built
from cameras before the robot moves.

\noindent\textbf{Safe manipulation.}
SafeDojo~\cite{safedojo} learns from world-model rollouts with safety
costs, AEGIS~\cite{vlsa} filters VLA actions with control barrier
functions, and SafeHarness~\cite{safeharness} verifies routes before a
program-based agent moves. These methods make the current action safe. A
collision-free placement can still block a later grasp or exhaust the time
budget, so we also check later skills in the scenes that earlier ones are
predicted to leave.

\noindent\textbf{Rehearsal in simulation.}
Real-to-sim-to-real methods reconstruct the scene and test plans in it
before acting~\cite{simify,synctwin}. EToT~\cite{etot} revises action
branches using VLM judgments of simulated outcomes, and
Robot-GST~\cite{robotgst} checks a fixed sequence for reachability,
collisions, and goal satisfaction. STeP~\cite{step} states temporal
requirements in temporal logic and enforces them during execution. To our
knowledge, none of these both searches orders and placements with robot
feasibility checked and predicts before acting whether the plan meets its
deadlines.

\section{Problem Formulation}
\label{sec:problem}

We consider long-horizon manipulation tasks in a workspace containing movable objects $\mathcal{O}$ and fixtures $\mathcal{F}$. Let $s=(q,x)\in\mathcal{S}$ denote the robot-environment state, where $q$ is the robot configuration and $x$ describes the scene, including object poses, articulated fixture configurations, and contact or attachment relationships. We assume that the robot's geometry, fixture models, and a catalog of object meshes are known, but the scene state must be estimated from RGB-D observations and robot proprioception.

A task $\mathcal{P}=\langle\ell,s_0,T\rangle$ is specified by a natural-language instruction $\ell$, an initial state $s_0$, and an overall deadline $T$. The instruction defines a set of task requirements $\Psi=\{\psi_i\}_{i=1}^{N}$, such as placing objects at target locations or keeping an object on a stove for a minimum duration. Each requirement $\psi_i$ defines a condition on the execution trajectory, and the requirements need not be satisfied in a fixed order. The task is both spatially and temporally constrained: execution must also avoid unsafe states $\mathcal{A}\subseteq\mathcal{S}$ and satisfy additional temporal constraints $\mathcal{T}=\{(\mathcal{U}_m,d_m)\}_{m=1}^{M}$, which require the conditions in $\mathcal{U}_m\subseteq\Psi$ to be fulfilled by deadline $d_m$.
These constraints define task success but are not explicitly provided to the robot, which must be inferred from instruction $\ell$.

\begin{figure*}[t]
\centering
\includegraphics[width=\textwidth]{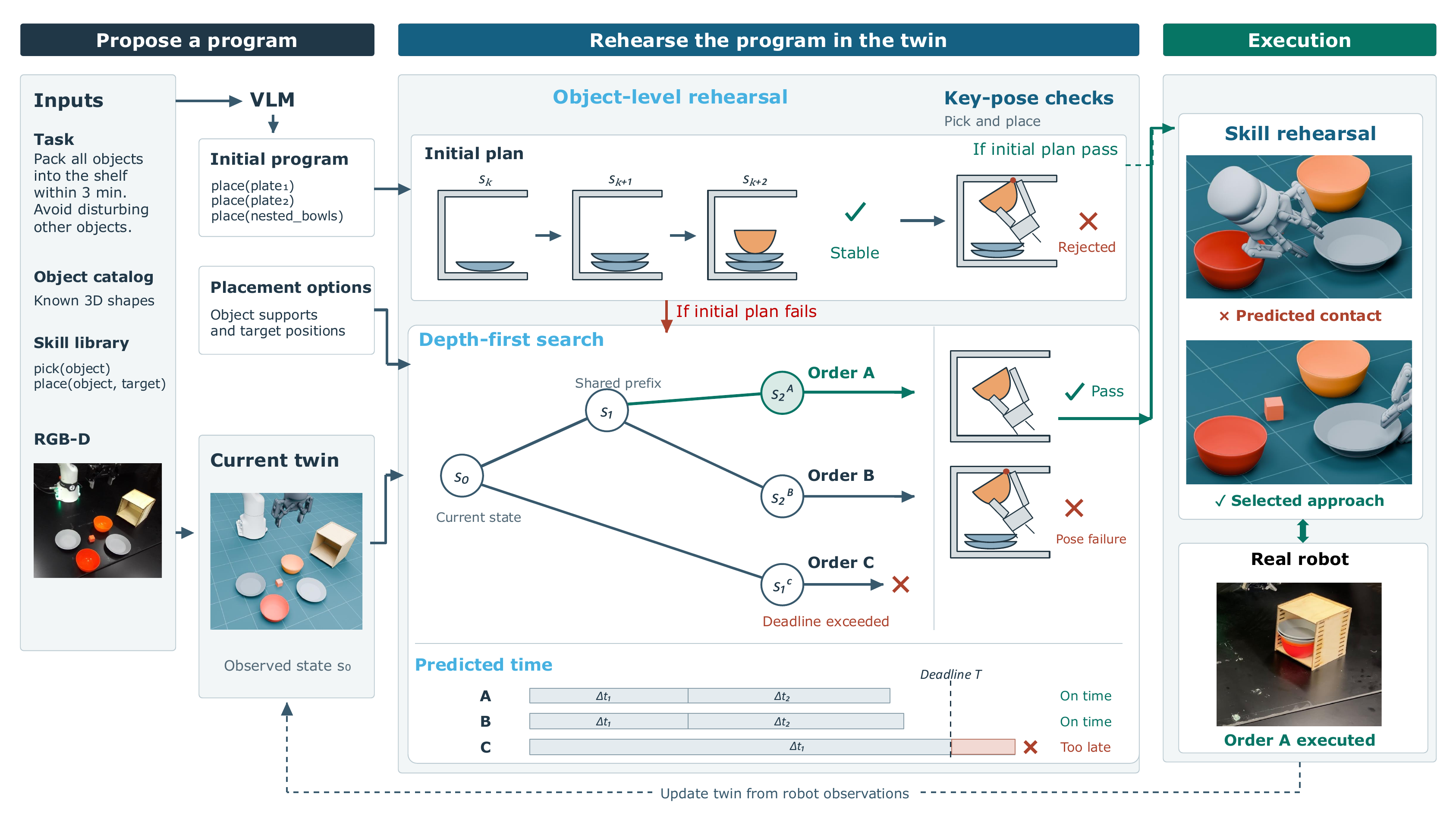}
\caption{\textbf{One explicit scene connects proposal, prediction, and execution.} Local checks evaluate candidate skill motions. Selective rehearsal predicts intermediate arrangements and checks later skills; refusal guides search over proposed alternatives and, if none passes, a rehearsed VLM rewrite. Execution updates the scene, and recovery continues from the reached state.}
\label{fig:framework}
\end{figure*}

An execution $\xi=\{(s(t),u(t)):0\le t\le t_{\mathrm{end}}\}$ comprises
state and control trajectories, where $u(t)$ is the robot's control input.
Let $\mathcal{D}(s_0)$ denote executions that start at $s_0$ and satisfy the
system dynamics, kinematic limits, and actuation limits. Each requirement is
evaluated over the execution: $\psi_i(\xi,t_i)=1$ indicates that requirement
$i$ is satisfied with completion time $t_i$. This accommodates both persistent
placement goals and temporary dwell conditions.

We seek an execution and completion times $t_i\in[0,t_{\mathrm{end}}]$ that
minimize a task-dependent execution cost $J$:
\begin{subequations}
\label{eq:problem}
\begin{align}
\min_{\xi,\,t_{\mathrm{end}},\,\{t_i\}}\quad
    & J(\xi) \label{eq:objective}\\
\mathrm{s.t.}\quad
    & \xi\in\mathcal{D}(s_0), \label{eq:feas}\\
    & s(t)\notin\mathcal{A},
      && \forall t\in[0,t_{\mathrm{end}}], \label{eq:safe}\\
    & \psi_i(\xi,t_i)=1,
      && i=1,\ldots,N, \label{eq:reach}\\
    & t_{\mathrm{end}}\le T, \label{eq:deadline}\\
    & t_i\le d_m,
      && \forall m,\ \forall\psi_i\in\mathcal{U}_m. \label{eq:time}
\end{align}
\end{subequations}
A locally feasible action may obstruct later operations or leave too
little time to finish. Sec.~\ref{sec:method} grounds this problem in skill
sequences $\pi$, with $J(\pi):=J(\xi_\pi)$ for their induced executions.

\section{Method}
\label{sec:method}
Fig.~\ref{fig:framework} summarizes our method. A digital twin
reconstructed from RGB-D images approximates transition dynamics. A VLM proposes a skill-based
program and alternative placements. \emph{Program rehearsal}
predicts intermediate scenes, checks geometric feasibility and
timing, and guides search over alternative orders and placements
when the program is rejected. If the search finds none, the VLM returns a new program and new options, which go through the same steps. During execution, \emph{skill rehearsal}
checks each skill's full motion in the updated twin. Failures
trigger VLM-based recovery from the reached state.

\subsection{Skills, twin, and program}
\label{sec:inputs}\label{sec:skills}\label{sec:reconstruction}\label{sec:program}
\noindent\textbf{Skills.} A skill $\phi(o,\theta)$ from the library $\Phi$
acts on an object $o$ with continuous parameters $\theta$, such as a grasp
or a placement. Executed in state $s$, it takes time
$\tau_\phi(s,o,\theta)$. It is feasible, in the sense
of~\eqref{eq:feas}--\eqref{eq:safe}, if the robot can execute it without
interpenetration and every released object ends at rest.

\noindent\textbf{Twin.} The twin is built from the first camera image
(Fig.~\ref{fig:framework}). A VLM names each object and assigns it a
catalog type, SAM~3~\cite{sam3} segments it, and
FoundationPose~\cite{foundationpose} registers its mesh to the masked
depth. Unexplained depth becomes box obstacles. Before executing a skill, object
poses are re-estimated and the twin is reset to them, so errors do not
accumulate.

\noindent\textbf{Program.} Given the instruction $\ell$, an image of the
initial scene, the twin's scene summary, and the skill documentation, the
VLM returns a Python function \texttt{solve(robot)} and a set of placement
options in one answer (Fig.~\ref{fig:framework}). The options are one to
five alternative destinations per movable object, each a point on a
fixture or another object, and are used only if the program is refused.
The program calls the skills and uses conditionals on their success reports to choose the next step.
Running it yields a plan $\pi=\{\phi_k(o_k,\theta_k)\}_{k=1}^{K}$, the
sequence of its skill calls, with states $s_k$ and completion times
$b_k=b_{k-1}+\tau_{\phi_k}(s_{k-1},o_k,\theta_k)$, with $b_0 = 0$. We seek a plan that
satisfies~\eqref{eq:problem} with every skill feasible~\eqref{eq:feas}.
\begin{figure*}[t]
\centering
\includegraphics[width=\textwidth]{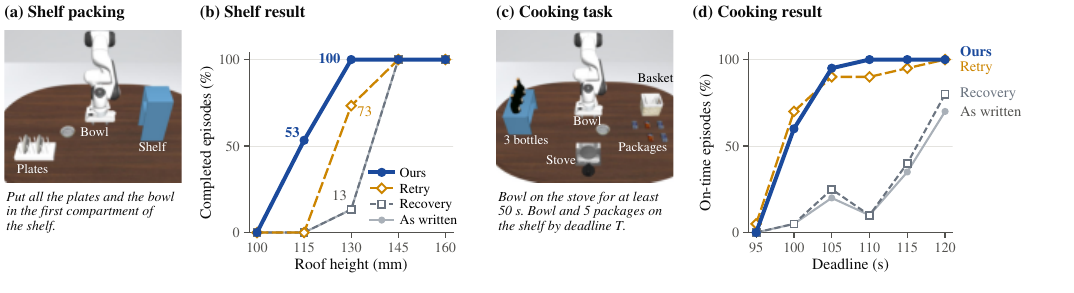}
\caption{\textbf{Long-horizon tasks under constraints.} (a, c) The two scenes.
(b) Shelf packing, executed. Episodes completed at each roof height ($n=15$). At 100\,mm no order is
executable, and ours declines all 15 episodes before moving. As written and recovery coincide. (d) Cooking,
executed on held-out layouts. Episodes meeting every goal by the deadline ($n=20$). At 95\,s, ours declines all 20 episodes. Programs are generated separately for each deadline, so the curves need not increase.}
\label{fig:constraints}
\end{figure*}
  \subsection{Program rehearsal}
  \label{sec:rehearsal}

Program rehearsal evaluates the complete program in the twin before the robot moves
(Fig.~\ref{fig:framework}). To keep it inexpensive, arm motions are not simulated. Only the effect of
each skill on the objects and the key configurations of the robot are evaluated. The program is run
with each skill replaced by a placeholder that records the call without moving the robot. This yields
the plan. Let $k=1,\ldots,K$ index its placements, each taken with the pick before it, where
placement $k$ moves object $o_k$ to destination $g_k$. Each placement undergoes two geometric checks,
at the object level and at the key-pose level, which approximate~\eqref{eq:feas}.

\noindent\textbf{Object level.}
The first check predicts the scene after each placement, with the robot omitted. Object $o_k$ is moved
in $\hat s_{k-1}$ along a carry path to $g_k$ by setting its pose directly. A path on which it
collides with the scene is rejected. The object is then released, and the scene is simulated until it
comes to rest. This yields the predicted scene $\hat s_k$, where $\hat s$ denotes the twin's estimate
of $s$. Placement $k$ passes if $o_k$ settles on its intended support without falling over and no
protected object moves by more than $\delta$.

\noindent\textbf{Key-pose level.}
The object level ignores the robot. The second check therefore takes the grasp and release candidates
of the placement's own skills in the predicted scenes, and tests only their key configurations. These
are the pre-grasp and grasp in $\hat s_{k-1}$, and the release in $\hat s_k$ with the object held in
the candidate grasp. The verdict $v_k$ is \emph{pass} if, for some pair of grasp and release, every
key configuration is reachable and collision-free. It is \emph{unknown} if this holds only after
shifting the predicted support by up to $\Delta$, and \emph{refused} otherwise. A placement that fails
the object level is also \emph{refused}. An \emph{unknown} placement is not refused. It is decided by
skill rehearsal during execution.

\noindent\textbf{Duration prediction.}
A model $\hat\tau$, fitted to prior executions, predicts the duration of each skill as a constant plus
a term proportional to the distance traveled by the end effector. The predicted end time of placement
$k$ is $\hat b_k=\sum_{j\le k}\bigl(\hat\tau_{\mathrm{pick},j}+\hat\tau_{\mathrm{place},j}\bigr)$. The
model does not predict retries or recovery, so a timing margin is applied in the acceptance condition.

\noindent\textbf{Acceptance.}
Let $k_i$ be the first placement after which the object of requirement
$\psi_i$ rests on its target support in the predicted scenes. The plan is
accepted if
\begin{equation}
\label{eq:accept}
\begin{aligned}
&v_k\neq\textit{refused}\ \ \forall k,\qquad k_i\le K\ \ \forall i,\qquad \hat b_K+\mu\le T,\\
&\hat b_{k_i}+\mu\le d_m\ \ \forall m,\ \forall\psi_i\in\mathcal{U}_m,
\end{aligned}
\end{equation}
the predicted form of~\eqref{eq:reach}
and~\eqref{eq:deadline}--\eqref{eq:time}, where $\mu$ is the timing margin. We use $\mu=5$\,s, and $\mu=2.5$\,s if no plan passes.
A timed rest of $d_{\mathrm{rest}}$ is measured on the predicted clock, from
placement to the object's next pick. On the benchmarks, the requirements and unsafe states are each suite's own success and safety criteria.

\noindent\textbf{Search.}
\label{sec:search}
If the plan is not accepted, a depth-first branch-and-bound
search~\cite{land1960branchbound} tries other orders and other destinations among the VLM's options
(Fig.~\ref{fig:framework}). Each step moves one object to one of its options, as in the object level.
The cost is the predicted duration under temporal constraints and the number of transfers under
spatial constraints. The search backtracks when a transfer fails, or when a lower bound on the total
cost exceeds the deadline or the best sequence found. Complete sequences go to the key-pose level in
order of cost. The first one accepted under~\eqref{eq:accept} is converted directly into a program.

\noindent\textbf{Rewrite.}
If the search accepts no sequence, the VLM is told which step and check failed and returns a new program and new
placement options, which are rehearsed and searched like the first ones. After two such calls without an accepted
plan, the robot declines without moving.

\subsection{Skill rehearsal, execution, and recovery}
\noindent\textbf{Skill rehearsal.}
\label{sec:skill-rehearsal}
Program rehearsal checks only key configurations in predicted scenes. Before execution in the real scene, we perform a skill rehearsal (Fig.~\ref{fig:framework}). The skill samples candidates, such as
grasps over yaws and depths, ranks them by a geometric score, and returns
the first whose full predicted motion is reachable and keeps a clearance
$\rho$ from every body it is not meant to touch to execute in the real scene.

\noindent\textbf{Execution.} Once the skill rehearsal successfully returns a feasible candidate, the real robot executes it and updates the twin, moving to the next step of the plan. When the program ends, the VLM compares the start and current images and either
declares the task complete or starts recovery.

\noindent\textbf{Recovery.} When a skill fails, or skill rehearsal finds no feasible
candidate and the skill does not move, the VLM is called with the program, its skill
reports, and the start and current images and scene summaries. From the current
state, without resetting the scene, it chooses one of three actions: continue the
program, which follows the fallback behavior written in the original code; write
new code; or give up. At most four recovery calls are allowed
per episode.

\begin{figure*}[t]
\centering
\includegraphics[width=\textwidth]{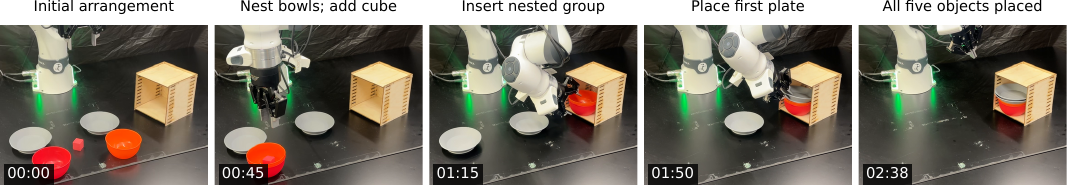}
\caption{\textbf{Real-arm shelf packing.} Rehearsal refuses VLM's plates-first program, search selects
bowls first, and the robot executes it. Frames show the first of five successful runs; labels are video
timestamps.}
\label{fig:hardware}
\end{figure*}

\section{Results}
\begin{figure}[t]
\centering
\includegraphics[width=0.9\columnwidth]{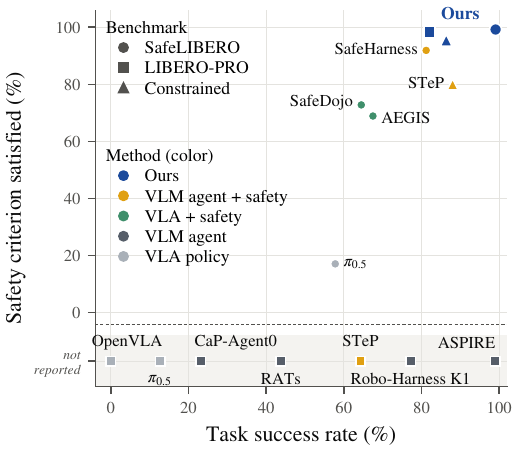}
\caption{\textbf{Task success versus safety.} Shape: benchmark; color: method type.
Safety is obstacle avoidance (SafeLIBERO), no other object moved $>$1\,cm
(LIBERO-PRO), or rule satisfaction (Constrained). The lower lane reports task
success only. Declined episodes count as task failures that satisfy the safety criterion. ASPIRE tunes each
task's program on separate seeds before evaluation. Published values follow
their own protocols~\cite{vlsa,safedojo,safeharness,rats,step,rob_harness_k1,aspire}.}
\label{fig:baselines}
\end{figure}
\subsection{Long-horizon tasks with spatial and temporal constraints}
\label{sec:res-long}
We compare our complete method, with rehearsal, search, rewrite, and recovery (\texttt{Ours}) against three baselines;  \texttt{As written} executes the VLM's initial program,
\texttt{Recovery} additionally lets the VLM recover from the reached state. \texttt{Retry} adds
one self-check call and up to two feedback-driven retries with scene resets. All methods use simulator poses to isolate planning from perception and GPT-6 Astra with medium reasoning effort as the VLM.

\paragraph{Spatial constraint task}
This task requires a robot to pack a bowl and two plates into a shelf compartment
100--160\,mm high (Fig.~\ref{fig:constraints}a). At 130\,mm, the final
stack fits, but the gripper must tilt the bowl during insertion. If the
plates go in first, the bowl hits the roof.
The feasible strategy is therefore to place the bowl first (Fig.~\ref{fig:teaser}). The VLM proposes plates-first programs in 80\% of trials
($n=15$). Since the available skills cannot retrieve placed objects,
\texttt{As written} and \texttt{Recovery} each succeed in only 13.3\%
of trials. Object-level rehearsal accepts the final stack, but the
key-pose check rejects every plates-first program before execution.
Search finds a bowl-first alternative for each, bringing \texttt{Ours}
to \textbf{100\%} success, with one episode completed through recovery (Fig.~\ref{fig:constraints}b).
\texttt{Retry} reaches 73.3\% with up to three executions per episode
(1.9 on average). At 115\,mm, \texttt{Ours} completes 8 of 15 episodes and the other methods none.

\paragraph{Temporal task}

This task requires that the robot must cook a bowl on the stove for at least 50\,s and shelve the bowl
with five packages by a deadline (Fig.~\ref{fig:constraints}c). An
efficient plan starts the cooking first, and uses the cooking time to move
two of three bottles aside so the basket carrying all five packages fits
on the shelf. The prompt mentions neither the basket nor the bottles.
We test deadlines from 95 to 120\,s (Fig.~\ref{fig:constraints}d).
At 105\,s ($n={}$20), on-time success is 20\% for \texttt{As written},
25\% for \texttt{Recovery}, and \textbf{95\%} for \texttt{Ours}.
All 19 accepted plans finish on time, and \texttt{Ours} declines the
remaining plan before motion. \texttt{Retry} reaches 90\% with up to
three executions per sample, resetting the scene and clock after each
failure. At 100\,s, \texttt{Ours} completes 12 of 20 episodes, declines four, and finishes four 0.5 to 2.6\,s late, while \texttt{Retry} completes 14.

\subsection{Hardware validation of shelf packing task}
\label{sec:res-hw}
We test our method on the shelf packing task on real hardware. Across five layouts, a Franka Panda with a Robotiq 2F-85 gripper packs
two bowls, two plates, and a cube into a 131.5\,mm-high compartment in
ten steps. The system estimates object poses from RGB-D images and
known meshes, then uses the resulting twin to rehearse the program and
check each skill's full path. In every layout, the VLM proposes placing
the plates first. Rehearsal rejects this order before motion because
the plates leave only 95.1\,mm of clearance, while a bowl held at its
grasp angle requires 114.6\,mm. Search finds a bowls-first order, and
the robot completes all ten steps in \textbf{all five layouts (100\%)}
without human intervention (Fig.~\ref{fig:hardware}). Planning averages
91.9\,s, including 41.8\,s for rehearsal and search. Execution averages
173.8\,s, and VLM calls cost \$0.12 per run.

\subsection{Safety on existing benchmarks}
\label{sec:res-bench}
We compare against prior baselines on SafeLIBERO, LIBERO-PRO, and
LIBERO-Constrained. The VLM writes one program per task from a reference
scene and reuses it across initial states. Object poses are estimated from RGB-D images and updated before each skill. No
simulator ground-truth poses are used. Counting the joint safety and task criteria success rate, our system achieves \textbf{98.4\%} on SafeLIBERO ($n=640$),
\textbf{81.7\%} on LIBERO-PRO ($n=240$), and \textbf{81.8\%} on
LIBERO-Constrained ($n=66$) (Table~\ref{tab:ablations},
Fig.~\ref{fig:baselines}). Program rehearsal refuses 47 of the 946 programs. These episodes were rerun with search and rewrite,
and the other 899 are taken from the run without program rehearsal.

Table~\ref{tab:ablations} ablates the two execution-time components.
Removing recovery from the system without program rehearsal lowers success by 3.1 percentage points on SafeLIBERO, 2.1
on LIBERO-PRO, and 7.6 on LIBERO-Constrained. Removing skill rehearsal has a
much larger effect. Without it, the VLM chooses every grasp, release, and
waypoint itself, with no candidate search or collision check. On matched
episodes with recovery off in both arms, success falls from 95.2\% to 49.2\%
on SafeLIBERO ($n=63$) and from 75.0\% to 40.0\% on LIBERO-PRO ($n=40$), even
though the VLM then writes a new program for each episode from that episode's
image. Of the 56 failures, 21 are missed grasps or wrong placements.

\begin{table}[t]
\centering
\caption{\textbf{Ablations (\%).} Success with each suite's protection or rule
criterion. $^{\dagger}$Recovery off, on 63 and 40 matched episodes, where
the system with skill rehearsal reaches 95.2 and 75.0. Rows are cumulative: each removes one more component, starting with program rehearsal.}
\label{tab:ablations}
\small
\begin{tabular}{@{}lccc@{}}
\toprule
& SafeLIBERO & LIBERO-PRO & Constrained \\
\midrule
\textbf{Full system} & \textbf{98.4} & \textbf{81.7} & \textbf{81.8} \\
No program rehearsal & 98.3 & 81.3 & 81.8 \\
No recovery & 95.2 & 79.2 & 74.2 \\
No skill rehearsal$^{\dagger}$ & 49.2 & 40.0 & --- \\
\bottomrule
\end{tabular}
\end{table}

\section{Discussion and Conclusion}
We asked how a robot can identify locally feasible actions that preserve
long-horizon spatio-temporal feasibility. Our answer is to rehearse the
program in a digital twin before acting. Rehearsal predicts the scenes that
earlier actions leave, checks whether the robot can still grasp and place
there, and tests predicted durations against the deadlines. When a program
is refused, search finds an order that rehearsal accepts, or the VLM rewrites it. This raised success
from 13.3\% to 100\% under a spatial constraint and on-time success from
20\% to 95\% under a temporal one, and the same refusal and repair
succeeded in all five real-robot layouts. A program should therefore be
checked not only for whether each step is feasible now, but for the space and
time it leaves for later steps. In ongoing work, we are running tasks with temporal constraints on the real
robot, testing tighter spatial and temporal constraints imposed in the same
program, and studying how safety margins relate to pose-estimation error.

\balance
\bibliographystyle{plainnat}
\bibliography{references}
\end{document}